\documentclass[letterpaper]{article} 
\usepackage{aaai2026}  
\usepackage{times}  
\usepackage{helvet}  
\usepackage{courier}  
\usepackage[hyphens]{url}  
\usepackage{graphicx} 
\usepackage{natbib}  
\usepackage{caption} 
\usepackage{algorithm}
\usepackage{algorithmic}
\usepackage{booktabs}
\usepackage{multirow}
\usepackage{colortbl}
\usepackage{xcolor}
\usepackage{amsmath}
\usepackage{amsfonts}
\usepackage{amssymb}
\usepackage{mathtools}
\usepackage{amsthm}
\usepackage{microtype}

\DeclareCaptionStyle{ruled}{labelfont=normalfont,labelsep=colon,strut=off} 

\definecolor{rowblue}{HTML}{E6F3FF}
\definecolor{lightgray}{gray}{0.9}

\theoremstyle{plain}

\theoremstyle{definition}

\theoremstyle{remark}

\newcommand{\redre}[1]{\textcolor{black}{#1}}

\title{DistillCast: On-Policy Preference Optimization via Self-Distillation \\
for Precipitation Nowcasting}
\author{
    Kaiyi Xu\textsuperscript{\rm 1,\rm 2}
    Junchao Gong\textsuperscript{\rm 2,\rm 3}
    WenXiao Zhao \textsuperscript{\rm 2,\rm 4}
    Haobo Li \textsuperscript{\rm 2}
    Fenghua Ling \textsuperscript{\rm 2}
    Ben Fei \textsuperscript{\rm 5}\thanks{Corresponding author.}
}
\affiliations{
    \textsuperscript{\rm 1}University of Science and Technology of China
    \textsuperscript{\rm 2}Shanghai Artificial Intelligence Laboratory \\
    \textsuperscript{\rm 3}Shanghai Jiao Tong University
    \textsuperscript{\rm 4}University of California,
    \textsuperscript{\rm 5}The Chinese University of Hong Kong

xukaiyi@pjlab.org.cn, 
benfei@cuhk.edu.hk.
}

\newcommand{\name}{DistillCast}

\begin{document}
\maketitle

\begin{abstract}
Probabilistic precipitation nowcasting mitigates over-smoothing by modeling rainfall distributions, but still struggles to accurately predict the location and intensity of extreme precipitation, which motivates preference optimization to explicitly align forecasts with skill-based objectives.
However, existing methods remain \textbf{\textit{closed and off-policy}}: they cannot move beyond behaviors already present in the pretrained model, and their fixed preference data also become increasingly misaligned as the policy evolves.
\redre{To overcome these limitations, we propose \textbf{\name}, the first framework to introduce self-distillation into preference optimization for precipitation nowcasting. 
By deriving teacher feedback jointly from privileged future radar observations and predictions from the evolving student, \name~naturally constructs on-policy corrected candidates beyond the student's native candidate space.}
\redre{Considering the multiscale nature of precipitation}, we further introduce a progressive variance adaptive diagnostic reward to evaluate these candidates.
\redre{It progressively shifts the diagnostic focus from global precipitation organization to local rainfall cores throughout denoising and adaptively weights the two diagnostics based on candidate discriminability.}
Preference optimization then distills the best corrections validated by the diagnostic reward into the student, preserving the learned corrective capabilities at inference without privileged future observations.
Experiments on three radar precipitation datasets show that \name~consistently improves four probabilistic models and \redre{outperforms the corresponding baselines by \textbf{up to 183\%} in regional extreme precipitation nowcasting.}
\end{abstract}

\section{Introduction}
\begin{figure}[ht]
    \centering
    \includegraphics[width=1\linewidth]{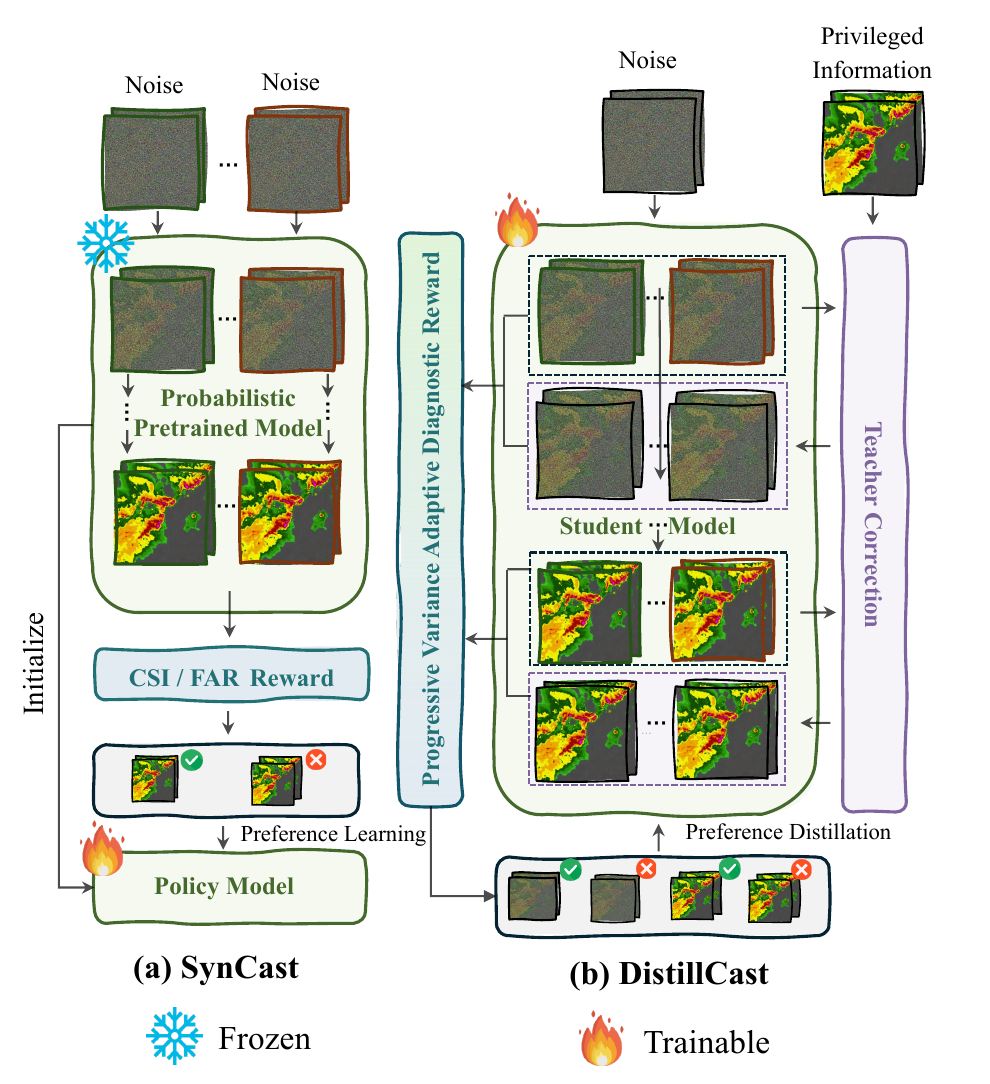}
    \caption
    {Comparison of preference learning paradigms in probabilistic precipitation nowcasting. (a) SynCast performs closed, off-policy optimization over static samples. (b) DistillCast achieves on-policy preference optimization by distilling privileged teacher corrections driven by a progressive variance adaptive diagnostic reward. }
    \label{fig:teaser}
\end{figure}

Precipitation nowcasting, which involves predicting local rainfall intensity within a short-term window (e.g., 0--6 hours), plays a critical role in disaster prevention and crisis management~\cite{zhang2023skilful, prudden2020review, sokol2021role, li2025cllmate, li2025pipe}. 
As the frequency of extreme climate events rises globally, the demand for high-fidelity, reliable nowcasting is increasing.
Enabled by large public radar datasets (e.g., SEVIR and HKO-7~\cite{veillette2020sevir,shi2017deep}), data-driven deep learning has become the dominant paradigm and has achieved remarkable progress.

Mainstream precipitation nowcasting models can be broadly categorized into three classes: deterministic~\cite{gao2022earthformer, wang2022predrnn}, probabilistic~\cite{ravuri2021skilful, gao2023prediff}, and hybrid~\cite{gong2024cascast, yu2024diffcast}. 
Deterministic models optimize the root mean square error (RMSE) to estimate the conditional mean of future precipitation, but they often suffer from overly smooth predictions. 
In contrast, probabilistic and hybrid approaches model the distribution of future precipitation. 
While these methods mitigate the smoothing effect, they impose no explicit constraint on sparse heavy-rainfall cores, often resulting in displaced cores and excessive false alarms~\cite{luo2022experimental}.
This motivates a dedicated post-training stage that further aligns probabilistic nowcasting models from generating distributionally plausible forecasts toward accurately capturing extreme precipitation cores.

Preference learning has therefore been introduced into probabilistic precipitation nowcasting as a post-training paradigm. 
For example, SynCast~\cite{xu2025syncast} constructs trajectory-level preferences using forecast skill metrics such as the Critical Success Index (CSI) and False Alarm Ratio (FAR), and optimizes the model toward trajectories that better capture extreme precipitation cores.
\redre{However, preference learning in precipitation nowcasting remains \textit{\textbf{closed and off-policy}}}. 
Its supervision is confined to a fixed set of trajectories sampled from the pretrained model, \redre{restricting optimization to precipitation patterns and evolution dynamics already learned by the original policy.}
Moreover, as the policy evolves, these fixed preferences become increasingly misaligned with its current distribution, \redre{which leads to inaccurate preference labels and thereby limits further improvement in forecasting skill.}

To address these challenges, we propose \textbf{\textit{\name}}, an on-policy preference optimization framework via self-distillation for probabilistic precipitation nowcasting.
\redre{Specifically, \name~establishes a teacher-student self-distillation scheme driven by privileged future radar observations. 
By treating the evolving policy as the student, \name~constructs preferences at the states exposed by the student, keeping supervision aligned with policy evolution and mitigating the off-policy bias caused by static preferences.
Meanwhile, the teacher uses privileged future radar observations to directly correct student's native candidates, thereby breaking the closed candidate space and providing clear optimization directions for correcting errors in precipitation location and intensity.}
\redre{Building upon this, we further propose a progressive variance adaptive diagnostic reward to construct preference pairs aligned with multiscale precipitation dynamics during denoising.}
This reward dynamically shifts focus from global organization to local rainfall cores while adaptively weighting both diagnostic components based on candidate discriminability.
Finally, preference optimization selectively distills the validated corrections into the student, allowing it to retain this capability at inference time without future observations.

Our contributions are summarized as follows:
\begin{itemize}
    \item We propose \name, the first framework to integrate the principles of on-policy self-distillation with preference optimization for probabilistic precipitation nowcasting. 
    It transforms closed and off-policy preference optimization over fixed candidates into on-policy preference optimization that distills privileged teacher corrections.
    \item We develop on-policy candidate construction through privileged teacher correction, together with a progressive variance adaptive diagnostic reward for constructing multiscale stepwise preferences.
    \item Experiments demonstrate consistent performance gains across multiple datasets and diffusion-based nowcasting models, achieving up to a 183\% improvement for extreme precipitation.
\end{itemize}

\section{Task Definition and Preliminaries}
\subsection{Task Definition}
Precipitation nowcasting is formulated as a classic spatiotemporal prediction problem~\cite{shi2015convolutional}. 
Given a sequence of historical radar echo frames $\mathbf{x} \in \mathbb{R}^{T' \times C \times H \times W}$ as the condition, the goal is to predict the subsequent sequence $\mathbf{y} \in \mathbb{R}^{T \times C \times H \times W}$. 
$H$ and $W$ denote the coverage range of radar data, and $C$ represents the channel dimension, which is set to $1$. 
\subsection{Preliminaries}
\subsubsection{Diffusion Models}
The forward process of the diffusion model gradually adds random Gaussian noise to the clean latent image $y_0$ to obtain the noisy state $y_t$ at timestep $t$, following a Markov chain~\cite{DBLP:conf/nips/HoJA20}:
\begin{equation}
q(y_t \mid y_0) = \mathcal{N}\big(y_t; \overline{\alpha}_t\, y_0, (1-\overline{\alpha}_t) I\big),
\end{equation}
where $\bar{\alpha}_t = \prod_{s=1}^{t} (1-\beta_s)$ and $\beta_s \in (0, 1)$ is a pre-defined noise schedule. 
Under this schedule, the latent state $y_T$ becomes pure Gaussian noise $\mathcal{N}(0, I)$ at timestep $T$.
The backward process aims to reconstruct the clean signal $y_0$ from the noisy latent $y_T$ via iterative denoising, which is formulated according to DDIM~\cite{song2020denoising} as:
\begin{equation}
y_{t-1} = \sqrt{\bar{\alpha}_{t-1}} \hat{y}_{0,t} + \sqrt{1-\bar{\alpha}_{t-1}-\sigma_t^2} \cdot \epsilon_{\theta}(y_t, t) + \sigma_t \epsilon,
\end{equation}
\begin{equation}
\hat{y}_{0,t} = \frac{y_t - \sqrt{1-\bar{\alpha}_t}\epsilon_{\theta}(y_t, t)}{\sqrt{\bar{\alpha}_t}},
\end{equation}
\begin{equation}
\sigma_t = \eta \sqrt{\frac{1-\bar{\alpha}_{t-1}}{1-\bar{\alpha}_t}} \sqrt{1-\frac{\bar{\alpha}_t}{\bar{\alpha}_{t-1}}},
\end{equation}
where $\epsilon_{\theta}(y_t, t)$ is the noise prediction of $y_t$, $\epsilon \sim \mathcal{N}(0, I)$ is random noise and $\eta \in [0, 1]$ controls the stochasticity.

\subsubsection{Preference Optimization for Diffusion Models}
Given a preferred sample $y^w_0$ and a dispreferred sample $y^l_0$ selected based on metrics such as CSI or FAR, SynCast propagates the preference label to all intermediate denoising steps, thereby constructing preference pairs $(y_t^w, y_t^l)$ throughout the diffusion process.
The model $p_\theta$ is optimized to prioritize the generation of $y^w_t$ over $y^l_t$ like Diffusion-DPO~\cite{wallace2024diffusion} by minimizing:
\begin{equation}
\begin{aligned}
\mathcal{L} = -\mathbb{E}_{\substack{y^w_{t} \sim p_\theta(\cdot|y^w_0, \mathbf{x}) \\ y^l_{t} \sim p_\theta(\cdot|y^l_0, \mathbf{x})}} \bigg[ \log \sigma \bigg( & \beta \log \frac{p_\theta(y^w_t|t, \mathbf{x})}{p_{\text{ref}}(y^w_t|t, \mathbf{x})} - \\
& \beta \log \frac{p_\theta(y^l_t|t, \mathbf{x})}{p_{\text{ref}}(y^l_t|t, \mathbf{x})} \bigg) \bigg],
\end{aligned}
\label{eq:PTOLoss}
\end{equation}
where $\beta$ is a hyperparameter controlling the strength of the KL-divergence penalty, $p_\theta$ represents the conditional diffusion model being optimized, and $p_{\text{ref}}$ denotes the frozen reference model initialized with the pre-trained weights.

\section{Methods}
\begin{figure*}[ht]
    \centering
    \includegraphics[width=0.70\linewidth]{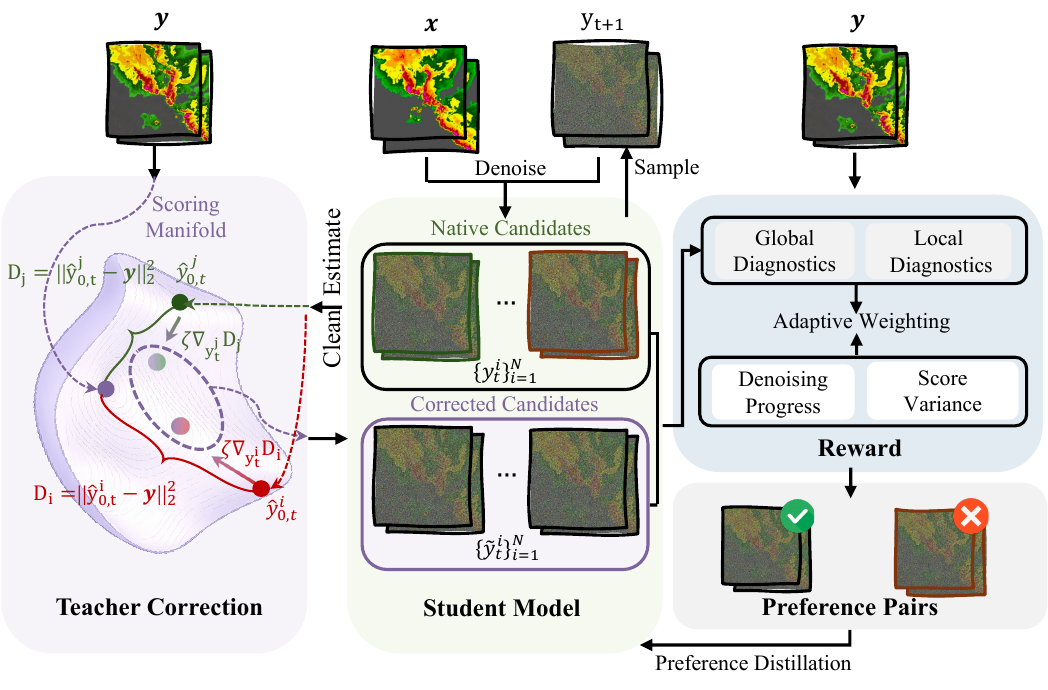}
    \caption{Overview of the proposed \name~framework. At each denoising step, the student samples $N$ native candidates $\{{y}_t^i\}_{i=1}^N$, with one selected to advance the trajectory. Using privileged future observation $y$, the teacher produces corrected candidates $\{\tilde{y}_t^i\}_{i=1}^N$. A progressive variance adaptive reward then evaluates all candidates by balancing global and local diagnostics according to denoising progress and score variance, yielding preference pairs for distillation into the student.}
    \label{fig:method}
\end{figure*}
\label{fig:method}
\subsection{Overview}
\name~reformulates closed preference optimization over fixed candidates for probabilistic precipitation nowcasting as on-policy preference optimization that distills privileged teacher corrections.
Starting with a pretrained probabilistic nowcasting model, \name~constructs on-policy preferences by introducing teacher corrections at the states exposed by the student (Sec.4.2) and ranking the candidates with a progressive variance adaptive diagnostic reward (Sec.4.3).
These preferences are then used to distill the validated corrections into the student (Sec.4.4), preserving the learned corrective capability without future observations at inference time.
The overall framework of \name~ is illustrated in Fig.~\ref{fig:method} and its pseudocode is provided in Appendix E.

\subsection{Bridging On-Policy Self-Distillation and Preference Optimization}
On-Policy Self-Distillation (OPSD)~\cite{zhao2026self} allows the same model to act as both student and teacher under different information conditions, with the privileged teacher supervising trajectories generated by the student. 
Building on this principle, we regard the probabilistic nowcasting model being optimized $p_\theta$ as the student, the future radar observations $\mathbf{y}$ as privileged information available only during training, and a correction operator conditioned on privileged information $\mathcal{T}_{\theta,\mathbf{y}}$ as the teacher. 
Unlike standard OPSD, $\mathcal{T}_{\theta,\mathbf{y}}$ provides corrections to student candidates rather than an explicit teacher distribution. 
We therefore convert the relative quality of native and corrected candidates at the same exposed state into preference pairs, and use preference optimization to selectively distill validated teacher corrections.

\subsection{On-Policy Candidate Construction via Privileged Teacher Correction}
\label{sec:candidate_augmentation} 
To move beyond the closed candidate space of the pretrained model, \name~dynamically corrects the denoising state exposed by the student.
Specifically, given a denoising state $y_{t+1}$, the student first samples $N$ native candidates from its current reverse transition as follows:
\begin{equation}
\mathcal{Y}_{t}^{s}
=
\{y_t^i\}_{i=1}^{N},
\qquad
y_t^i
\sim
p_\theta(\cdot \mid y_{t+1}, t, \mathbf{x}),
\label{eq:native_candidates}
\end{equation}
where $y_t^i$ is the $i$-th candidate state at denoising step $t$,
$\mathcal{Y}_{t}^{s}$ is the corresponding native candidate set, and
$\mathbf{x}$ denotes the historical radar observations.
For every $y_t^i\in\mathcal{Y}_t^s$, the student predicts its clean
forecast estimate:
\begin{equation}
\widehat{y}_{0,t}^{\,i}
=
\frac{
y_t^i
-
\sqrt{1-\bar{\alpha}_t}\,
\epsilon_\theta(y_t^i,t,\mathbf{x})
}{
\sqrt{\bar{\alpha}_t}
},
\qquad i=1,\ldots,N.
\label{eq:clean_estimate}
\end{equation}
Conditioned on privileged information $\mathbf{y}$, the teacher then corrects each candidate as follows:
\begin{equation}
\begin{aligned}
\widetilde{y}_t^i
&=
\mathcal{T}_{\theta,\mathbf{y}}(y_t^i) \\
&=
y_t^i
-
\zeta
\nabla_{y_t^i}
\left\|
\widehat{y}_{0, t}^{\,i}
-
\mathbf{y}
\right\|_2^2,
\end{aligned}
\label{eq:teacher_correction}
\end{equation}
where $\zeta$ controls the correction strength.
The unmodified student candidates and the corrected alternatives form a hybrid candidate pool $\mathcal{Y}_t=\{y_t^i\}_{i=1}^{N}\cup\{\widetilde{y}_t^i\}_{i=1}^{N}$.
A native candidate is sampled from $\mathcal{Y}_t^s$ to advance the denoising trajectory, whereas the corrected alternatives are used exclusively for preference construction.
This separation ensures that native candidates maintain preference optimization within the student's reachable state space, while teacher-corrected candidates provide privileged improvement signals.

\begin{table*}[t!]
\centering
\footnotesize
\setlength{\tabcolsep}{2.8pt}
\begin{tabular}{cccccccccccc}
\toprule
Space & Models & CSI-19 & CSI-28 & CSI-35 & CSI-40 & CSI-47 & CSI-47-P4 & CSI-47-P16 & CSI-Avg & POD & HSS \\
\midrule

\multirow{10}{*}{Latent}
 & CasCast & 0.544 & 0.413 & 0.226 & 0.140 & \underline{0.068} & \underline{0.078} & 0.030 & 0.278 & 0.353 & 0.400 \\ \addlinespace[2pt]
 & \multirow{2}{*}{+SynCast} & \textbf{0.560} & \underline{0.434} & \underline{0.247} & \underline{0.141} & 0.058 & 0.072 & \underline{0.038} & \underline{0.288} & \underline{0.363} & \underline{0.415} \\
 &  & \textbf{(+2.94\%)} & \underline{(+5.08\%)} & \underline{(+9.29\%)} & \underline{(+0.714\%)} & (-14.7\%) & (-7.69\%) & \underline{(+26.7\%)} & \underline{(+3.60\%)} & \underline{(+2.83\%)} & \underline{(+3.75\%)} \\ \addlinespace[2pt]

 &  & \underline{0.552} & \textbf{0.437} & \textbf{0.269} & \textbf{0.166} & \textbf{0.106} & \textbf{0.121} & \textbf{0.085} & \textbf{0.306} & \textbf{0.446} & \textbf{0.440} \\
 & \multirow{-2}{*}{+Ours} & \underline{(+1.47\%)} & \textbf{(+5.81\%)} & \textbf{(+19.0\%)} & \textbf{(+18.6\%)} & \textbf{(+55.9\%)} & \textbf{(+55.1\%)} & \textbf{(+183\%)} & \textbf{(+10.1\%)} & \textbf{(+26.3\%)} & \textbf{(+10.0\%)} \\
\cmidrule(lr){2-12} \addlinespace[4pt]

 & SynWeather & 0.538 & 0.407 & 0.233 & \underline{0.154} & \underline{0.090} & \underline{0.115} & \underline{0.103} & 0.284 & 0.350 & 0.411 \\ \addlinespace[2pt]
 & \multirow{2}{*}{+SynCast} & \underline{0.554} & \underline{0.431} & \underline{0.248} & \underline{0.154} & 0.085 & 0.110 & 0.096 & \underline{0.295} & \underline{0.383} & \underline{0.426} \\
 &  & \underline{(+2.97\%)} & \underline{(+5.90\%)} & \underline{(+6.44\%)} & \underline{(+0.000\%)} & (-5.56\%) & (-4.35\%) & (-6.80\%) & \underline{(+3.87\%)} & \underline{(+9.43\%)} & \underline{(+3.65\%)} \\ \addlinespace[2pt]

 &  & \textbf{0.556} & \textbf{0.441} & \textbf{0.270} & \textbf{0.172} & \textbf{0.108} & \textbf{0.140} & \textbf{0.233} & \textbf{0.309} & \textbf{0.421} & \textbf{0.447} \\
 & \multirow{-2}{*}{+Ours} & \textbf{(+3.35\%)} & \textbf{(+8.35\%)} & \textbf{(+15.9\%)} & \textbf{(+11.7\%)} & \textbf{(+20.0\%)} & \textbf{(+21.7\%)} & \textbf{(+126\%)} & \textbf{(+8.80\%)} & \textbf{(+20.3\%)} & \textbf{(+8.76\%)} \\
\midrule

\multirow{10}{*}{Pixel}
 & DiffCast & \underline{0.548} & 0.421 & 0.256 & 0.178 & 0.119 & 0.148 & 0.143 & 0.304 & 0.394 & 0.438 \\ \addlinespace[2pt]
 & \multirow{2}{*}{+SynCast} & \textbf{0.553} & \textbf{0.431} & \underline{0.262} & \underline{0.180} & \underline{0.123} & \underline{0.152} & \underline{0.146} & \underline{0.310} & \underline{0.401} & \underline{0.450} \\
 &  & \textbf{(+0.91\%)} & \textbf{(+2.38\%)} & \underline{(+2.34\%)} & \underline{(+1.12\%)} & \underline{(+3.36\%)} & \underline{(+2.70\%)} & \underline{(+2.10\%)} & \underline{(+1.97\%)} & \underline{(+1.78\%)} & \underline{(+2.74\%)} \\ \addlinespace[2pt]

 &  & \textbf{0.553} & \underline{0.430} & \textbf{0.268} & \textbf{0.184} & \textbf{0.129} & \textbf{0.155} & \textbf{0.155} & \textbf{0.313} & \textbf{0.453} & \textbf{0.452} \\
 & \multirow{-2}{*}{+Ours} & \textbf{(+0.91\%)} & \underline{(+2.14\%)} & \textbf{(+4.69\%)} & \textbf{(+3.37\%)} & \textbf{(+8.40\%)} & \textbf{(+4.73\%)} & \textbf{(+8.39\%)} & \textbf{(+2.96\%)} & \textbf{(+15.0\%)} & \textbf{(+3.20\%)} \\
\cmidrule(lr){2-12} \addlinespace[4pt]

 & $SynCast_{base}$ & 0.570 & 0.441 & 0.262 & 0.178 & 0.112 & 0.127 & 0.148 & 0.313 & 0.380 & 0.445 \\ \addlinespace[2pt]
 & \multirow{2}{*}{+SynCast} & \underline{0.577} & \underline{0.452} & \underline{0.280} & \underline{0.190} & \underline{0.125} & \textbf{0.157} & \underline{0.174} & \underline{0.325} & \underline{0.402} & \underline{0.467} \\
 &  & \underline{(+1.23\%)} & \underline{(+2.49\%)} & \underline{(+6.87\%)} & \underline{(+6.74\%)} & \underline{(+11.6\%)} & \textbf{(+23.6\%)} & \underline{(+17.6\%)} & \underline{(+3.83\%)} & \underline{(+5.79\%)} & \underline{(+4.94\%)} \\ \addlinespace[2pt]

 &  & \textbf{0.578} & \textbf{0.462} & \textbf{0.288} & \textbf{0.193} & \textbf{0.130} & \underline{0.152} & \textbf{0.220} & \textbf{0.330} & \textbf{0.435} & \textbf{0.474} \\
 & \multirow{-2}{*}{+Ours} & \textbf{(+1.40\%)} & \textbf{(+4.76\%)} & \textbf{(+9.92\%)} & \textbf{(+8.43\%)} & \textbf{(+16.1\%)} & \underline{(+19.7\%)} & \textbf{(+48.6\%)} & \textbf{(+5.43\%)} & \textbf{(+14.5\%)} & \textbf{(+6.52\%)} \\

\bottomrule
\end{tabular}
\caption{Comparison of different models on MeteoNet datasets. Parentheses indicate percentage improvement over the base model.}
\label{tab:model_comparison}
\end{table*}

\subsection{Progressive Variance Adaptive Diagnostic Reward}
\label{sec:reward}
Constructing stepwise preferences over the hybrid candidate pool $\mathcal{Y}_t$ requires an accurate scalar reward to rank candidate quality.
Given the multiscale evolution of precipitation~\cite{gong2024cascast} alongside the coarse-to-fine dynamics of diffusion denoising~\cite{yi2024towards}, we propose a progressive variance adaptive diagnostic reward.
This reward integrates global and local diagnostics, adaptively weighting their contributions based on denoising progress and score variance.

During early denoising, precipitation intensity remains unstable, while rainband location and mesoscale organization begin to emerge.
Following CoCA~\cite{liao2025step}, we adopt cosine similarity to evaluate the spatial pattern alignment while mitigating the effect of absolute intensity fluctuations, defining the global diagnostic as:
\begin{equation}
r_{\mathrm{glo},t}^{i}
=
\frac{
\widehat{y}_{0,t}^{\,i}\cdot\mathbf{y}
}{
\left\|\widehat{y}_{0,t}^{\,i}\right\|_2
\left\|\mathbf{y}\right\|_2
}.
\end{equation}
As denoising proceeds, localized precipitation cores are increasingly resolved, but global diagnostics remain insensitive to these sparse structures.
To capture localized perceptual details, we introduce a local diagnostic based on Learned Perceptual Image Patch Similarity (LPIPS)~\cite{zhang2018unreasonable}, following recent meteorological applications~\cite{niu2026regional}:
\begin{equation}
\begin{aligned}
r_{\mathrm{loc},t}^{i}
&=
1 -
\operatorname{LPIPS}
\left(
\mathbf{m}\odot\widehat{y}_{0,t}^{\,i}, \,
\mathbf{m}\odot\mathbf{y}
\right), \\
\mathbf{m}
&=
\mathbb{I}(\mathbf{y}>\tau_{\mathrm{ext}}),
\end{aligned}
\label{eq:masked_lpips_reward}
\end{equation}
where $\tau_{\mathrm{ext}}$ is the heavy rainfall threshold and $\odot$ denotes elementwise multiplication.
The mask suppresses extensive background regions and focuses the perceptual comparison on intense precipitation cores.

To account for the multiscale nature of precipitation and the coarse-to-fine progression of denoising, we define a scale prior $\pi_{m,t}$ that gradually shifts emphasis from global precipitation organization to local extreme-rainfall cores as follows:
\begin{equation}
\pi_{\mathrm{loc},t}=s_t,\qquad
\pi_{\mathrm{glo},t}=1-s_t,
\quad
s_t=\frac{T-t}{T}.
\label{eq:progressive_prior}
\end{equation}
While $\pi_{m,t}$ captures this macro transition, it cannot determine which diagnostic better separates the current candidates. 
We therefore min-max normalize the scores of each diagnostic and compute the corresponding variance $\sigma_{m,t}^{2}$, where $m\in{\{\mathrm{glo},\mathrm{loc}}\}$.
Combining the scale prior with candidate discriminability, we define the adaptive diagnostic weight as:
\begin{equation}
w_{m,t}
=
\frac{
\pi_{m,t}\exp\left(\lambda \sigma_{m,t}^{2}\right)
}{
\sum\limits_{m' \in \{\mathrm{glo},\mathrm{loc}\}}
\pi_{m',t}\exp\left(\lambda \sigma_{m',t}^{2}\right)
},
\label{eq:adaptive_reward_weight}
\end{equation}
where $\lambda$ controls the influence of score variance.
The two diagnostics are combined into the final candidate score $r_t^i=w_{\mathrm{glo},t}\bar r_{\mathrm{glo},t}^{i}+w_{\mathrm{loc},t}\bar r_{\mathrm{loc},t}^{i}$. Candidates are then ranked by this score, with $y_t^w=\arg\max_{y_t^i\in\mathcal{Y}_t}r_t^i$ and $y_t^l=\arg\min_{y_t^i\in\mathcal{Y}_t}r_t^i$ forming the stepwise preference pair.

\begin{figure*}[ht]
    \centering
    \includegraphics[width=0.8\linewidth]{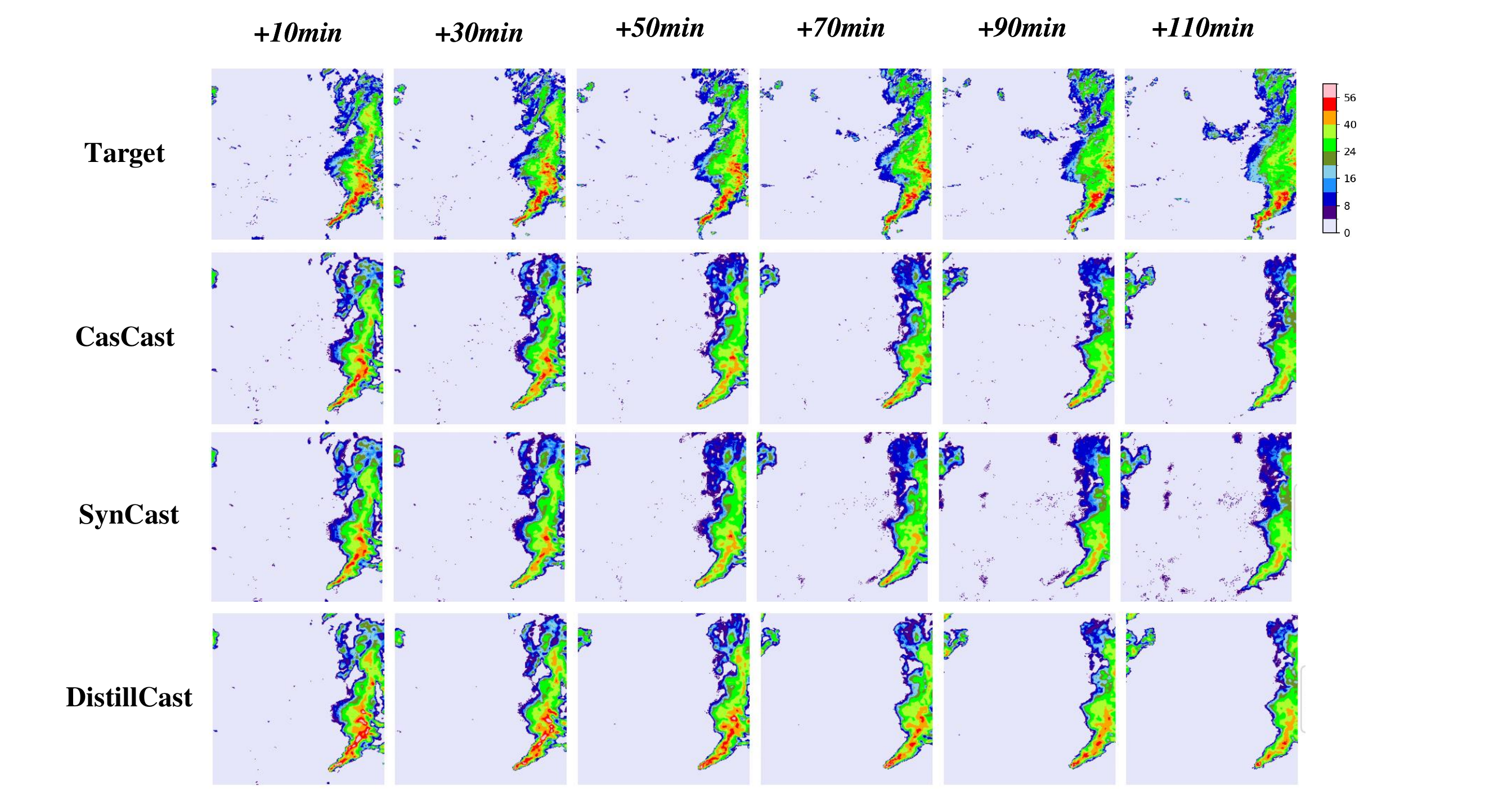}
    \caption{Visual comparison among CasCast and the preference optimization methods SynCast and DistillCast on the MeteoNet dataset.}
    \label{fig:main-result}
\end{figure*}

\subsection{Optimization Objective of \name}
\label{sec:loss}
The preceding modules produce a stepwise preference pair $(y_t^w,y_t^l)$ at each state $y_{t+1}$ exposed by the current student.
Let $\mathcal{D}_{\theta}$ denote the preference data dynamically constructed from the current student policy. Following DPO~\cite{rafailov2023direct}, we optimize the student as follows:
\begin{equation}
\begin{aligned}
\mathcal{L}
=
-
\mathbb{E}_{
(y_{t+1},y_t^w,y_t^l)\sim\mathcal{D}_{\theta}
}
\Bigg[
&\log \sigma
\Bigg(
\beta
\log
\frac{
p_{\theta}(y_t^w\mid y_{t+1},t,\mathbf{x})
}{
p_{\mathrm{ref}}(y_t^w\mid y_{t+1},t,\mathbf{x})
}
\\
&-
\beta
\log
\frac{
p_{\theta}(y_t^l\mid y_{t+1},t,\mathbf{x})
}{
p_{\mathrm{ref}}(y_t^l\mid y_{t+1},t,\mathbf{x})
}
\Bigg)
\Bigg].
\end{aligned}
\label{eq:preference_distillation}
\end{equation}
Native and corrected candidates are ranked jointly, so teacher corrections are reinforced only when diagnostically beneficial and suppressed otherwise. The objective thus selectively internalizes validated correction directions into the student for observation-free inference.

\section{Experiments}
\begin{table*}[t!]
\centering
\footnotesize
\setlength{\tabcolsep}{3pt}
\begin{tabular}{cccccccccccc}
\toprule
\multirow{2}{*}{Space} & \multirow{2}{*}{Models} & \multicolumn{5}{c}{SEVIR} & \multicolumn{5}{c}{HKO-7} \\ \cmidrule(lr){3-7} \cmidrule(lr){8-12}
\multicolumn{2}{c}{} & CSI-160 & CSI-181 & CSI-219 & CSI-Avg & HSS & CSI-5 & CSI-10 & CSI-30 & CSI-Avg & HSS \\
\midrule

\multirow{10}{*}{Latent}
 & CasCast & 0.291 & 0.257 & 0.155 & 0.413 & 0.539 & 0.394 & 0.278 & 0.147 & 0.380 & 0.521 \\ \addlinespace[2pt]
 & \multirow{2}{*}{+SynCast} & \underline{0.313} & \underline{0.273} & \underline{0.171} & \underline{0.436} & \underline{0.570} & \underline{0.398} & \underline{0.283} & \underline{0.150} & \underline{0.383} & \underline{0.533} \\
 &  & \underline{(+7.56\%)} & \underline{(+6.23\%)} & \underline{(+10.3\%)} & \underline{(+5.57\%)} & \underline{(+5.75\%)} & \underline{(+1.02\%)} & \underline{(+1.80\%)} & \underline{(+2.04\%)} & \underline{(+0.79\%)} & \underline{(+2.30\%)} \\ \addlinespace[2pt]

 &  & \textbf{0.326} & \textbf{0.290} & \textbf{0.186} & \textbf{0.442} & \textbf{0.574} & \textbf{0.402} & \textbf{0.286} & \textbf{0.154} & \textbf{0.386} & \textbf{0.538} \\
 & \multirow{-2}{*}{+Ours} & \textbf{(+12.0\%)} & \textbf{(+12.8\%)} & \textbf{(+20.0\%)} & \textbf{(+7.02\%)} & \textbf{(+6.49\%)} & \textbf{(+2.03\%)} & \textbf{(+2.88\%)} & \textbf{(+4.76\%)} & \textbf{(+1.58\%)} & \textbf{(+3.26\%)} \\
\cmidrule(lr){2-12} \addlinespace[4pt]

 & SynWeather & 0.233 & 0.199 & 0.113 & 0.363 & 0.480 & 0.390 & 0.267 & 0.126 & 0.374 & 0.512 \\ \addlinespace[2pt]
 & \multirow{2}{*}{+SynCast} & \underline{0.241} & \underline{0.206} & \underline{0.114} & \underline{0.370} & \underline{0.490} & \underline{0.392} & \underline{0.269} & \underline{0.127} & \underline{0.375} & \underline{0.513} \\
 &  & \underline{(+3.43\%)} & \underline{(+3.52\%)} & \underline{(+0.89\%)} & \underline{(+1.93\%)} & \underline{(+2.08\%)} & \underline{(+0.51\%)} & \underline{(+0.75\%)} & \underline{(+0.79\%)} & \underline{(+0.27\%)} & \underline{(+0.20\%)} \\ \addlinespace[2pt]

 &  & \textbf{0.246} & \textbf{0.215} & \textbf{0.123} & \textbf{0.373} & \textbf{0.504} & \textbf{0.393} & \textbf{0.274} & \textbf{0.130} & \textbf{0.377} & \textbf{0.523} \\
 & \multirow{-2}{*}{+Ours} & \textbf{(+5.58\%)} & \textbf{(+8.04\%)} & \textbf{(+8.85\%)} & \textbf{(+2.75\%)} & \textbf{(+5.00\%)} & \textbf{(+0.77\%)} & \textbf{(+2.62\%)} & \textbf{(+3.17\%)} & \textbf{(+0.80\%)} & \textbf{(+2.15\%)} \\
\midrule

\multirow{10}{*}{Pixel}
 & DiffCast & 0.234 & 0.202 & 0.115 & \underline{0.363} & 0.487 & \underline{0.440} & \underline{0.326} & \underline{0.183} & 0.417 & 0.562 \\ \addlinespace[2pt]
 & \multirow{2}{*}{+SynCast} & \underline{0.246} & \underline{0.211} & \underline{0.118} & \underline{0.363} & \textbf{0.505} & 0.439 & 0.317 & 0.176 & \underline{0.419} & \underline{0.570} \\
 &  & \underline{(+5.13\%)} & \underline{(+4.46\%)} & \underline{(+2.61\%)} & \underline{(+0.00\%)} & \textbf{(+3.70\%)} & (-0.23\%) & (-2.76\%) & (-3.83\%) & \underline{(+0.48\%)} & \underline{(+1.42\%)} \\ \addlinespace[2pt]

 &  & \textbf{0.249} & \textbf{0.215} & \textbf{0.122} & \textbf{0.369} & \underline{0.500} & \textbf{0.447} & \textbf{0.329} & \textbf{0.189} & \textbf{0.421} & \textbf{0.575} \\
 & \multirow{-2}{*}{+Ours} & \textbf{(+6.41\%)} & \textbf{(+6.44\%)} & \textbf{(+6.09\%)} & \textbf{(+1.65\%)} & \underline{(+2.67\%)} & \textbf{(+1.59\%)} & \textbf{(+0.92\%)} & \textbf{(+3.28\%)} & \textbf{(+0.96\%)} & \textbf{(+2.31\%)} \\
\cmidrule(lr){2-12} \addlinespace[4pt]

 & $SynCast_{base}$ & 0.272 & 0.234 & \underline{0.134} & 0.395 & 0.518 & 0.430 & 0.307 & 0.174 & 0.414 & 0.559 \\ \addlinespace[2pt]
 & \multirow{2}{*}{+SynCast} & \underline{0.274} & \underline{0.236} & \underline{0.134} & \underline{0.398} & \underline{0.532} & \underline{0.434} & \underline{0.313} & \underline{0.182} & \underline{0.419} & \underline{0.568} \\
 &  & \underline{(+0.73\%)} & \underline{(+0.85\%)} & \underline{(+0.00\%)} & \underline{(+0.76\%)} & \underline{(+2.70\%)} & \underline{(+0.93\%)} & \underline{(+1.95\%)} & \underline{(+4.60\%)} & \underline{(+1.21\%)} & \underline{(+1.61\%)} \\ \addlinespace[2pt]

 &  & \textbf{0.283} & \textbf{0.254} & \textbf{0.153} & \textbf{0.406} & \textbf{0.546} & \textbf{0.440} & \textbf{0.318} & \textbf{0.184} & \textbf{0.422} & \textbf{0.573} \\
 & \multirow{-2}{*}{+Ours} & \textbf{(+4.04\%)} & \textbf{(+8.55\%)} & \textbf{(+14.2\%)} & \textbf{(+2.78\%)} & \textbf{(+5.41\%)} & \textbf{(+2.33\%)} & \textbf{(+3.58\%)} & \textbf{(+5.75\%)} & \textbf{(+1.93\%)} & \textbf{(+2.50\%)} \\

\bottomrule
\end{tabular}
\caption{Comparison of different models on SEVIR and HKO-7 datasets.}
\label{tab:main_sevir_hko7}
\end{table*}

\subsection{Experimental Setup}
\subsubsection{Pretrained Models}
We compare \name~with SynCast~\cite{xu2025syncast} using four pretrained models: CasCast~\cite{gong2024cascast} and SynWeather~\cite{xu2026synweather} in the latent space, and DiffCast~\cite{yu2024diffcast} and the base model of SynCast~\cite{xu2025syncast} in the pixel space.

\subsubsection{Datasets}
We conduct experiments on three widely used precipitation nowcasting datasets: MeteoNet~\cite{larvor2021meteonet}, SEVIR~\cite{veillette2020sevir}, and HKO-7~\cite{shi2017deep}.
Detailed descriptions and data preprocessing procedures are provided in Appendix A and B.

\subsubsection{Implementation Details}
We train the pretrained model for 100K steps with a batch size of 16 on 4×140GB H200 GPUs. 
The model is optimized using AdamW with a cosine learning rate scheduler, decreasing the learning rate from $5\times10^{-4}$ to $1\times10^{-5}$.
During online post-training, we apply DDIM sampling with $\eta=1.0$ and 20 timesteps.
Since samples at early timesteps are dominated by noise and are difficult to reliably rank, preference signals are computed only for $y_t$ with $t \leq \kappa$. 
For latent-space models, we empirically set $\kappa=900$, while for pixel-space models we use $\kappa=600$. 
At each timestep $t$, we generate 10 candidate $y_{t-1}$ samples to form preference pairs. Comprehensive implementation details and configurations are documented in Appendix C.

\subsubsection{Evaluation Metrics}
Following prior work~\cite{gao2023prediff, yu2024diffcast}, we evaluate forecasting performance using the Probability of Detection (POD), Critical Success Index (CSI) and Heidke Skill Score (HSS), which are widely adopted metrics for precipitation~\cite{wilks2011statistical}:
\begin{equation}
\mathrm{POD} = \frac{\mathrm{TP}}{\mathrm{TP} + \mathrm{FN}},
\end{equation}
\begin{equation}
\mathrm{CSI} = \frac{\mathrm{TP}}{\mathrm{TP} + \mathrm{FN} + \mathrm{FP}},
\end{equation}
\begin{equation}
\mathrm{HSS} =
\frac{2 \left( \mathrm{TP} \cdot \mathrm{TN} - \mathrm{FN} \cdot \mathrm{FP} \right)}
{\left( \mathrm{TP} + \mathrm{FN} \right)\left( \mathrm{FN} + \mathrm{TN} \right)
+ \left( \mathrm{TP} + \mathrm{FP} \right)\left( \mathrm{FP} + \mathrm{TN} \right)},
\end{equation}
where $\mathrm{TP}$, $\mathrm{FN}$, $\mathrm{FP}$, and $\mathrm{TN}$ denote the numbers of true positives, false negatives, false positives, and true negatives, respectively. 
All metrics are computed at the pixel level after binarizing both predictions and ground truth according to predefined intensity thresholds, with the evaluated threshold values $\tau$ detailed in the Appendix A. 
Specifically, pixel values lower than $\tau$ are set to 0, and those equal to or exceeding $\tau$ are set to 1. 
Under this formulation, CSI measures the spatial overlap between predicted and observed precipitation regions, HSS further incorporates correct negatives to provide a more balanced evaluation, and POD quantifies the ability to successfully detect observed precipitation events. 
These pixel-wise metrics are known to be sensitive to small spatial misalignments. 
To alleviate this issue and better reflect spatial tolerance in real-world forecasting, we additionally compute the metrics after applying $4 \times 4$ and $16 \times 16$ average pooling to both forecasts and observations, following~\cite{gao2022earthformer, yu2024diffcast}.

\subsection{Main Results}
To verify the effectiveness of \name~on probabilistic nowcasting models, we conduct experiments on four models in two spaces: CasCast and SynWeather in latent space, and DiffCast and the base model of SynCast in pixel space.
Table~\ref{tab:model_comparison} shows the quantitative results of pretrained models against two preference optimization methods, SynCast and our proposed \name, on the MeteoNet dataset.
Based on these results, we summarize three main findings as follows.

\textbf{\name~ demonstrates excellent capability in forecasting high-intensity precipitation.}
Specifically, \name~improves CSI-47 by 55.9\% and 20.0\% over the corresponding pretrained CasCast and SynWeather models, respectively. 
As shown in Fig.\ref{fig:main-result}, \name~consistently captures intense precipitation cores with better structural coherence over time, while CasCast and SynCast progressively fail to predict the extreme precipitation centers, especially at longer lead times.
These improvements arise from the complementary roles of privileged teacher correction and the masked LPIPS diagnostic.
Teacher correction introduces observation informed candidates beyond the original student predictions, while masked LPIPS suppresses background dominance and prioritizes candidates that better preserve intense precipitation cores.
Preference optimization subsequently distills these validated corrective behaviors into the student.

\textbf{\name~demonstrates remarkable improvements in capturing multiscale precipitation.}
On CasCast and SynWeather, \name~improves CSI-47-Pool4 by 55.1\% and 21.7\%, and CSI-47-Pool16 by 183\% and 126\%, respectively.
These gains demonstrate improved forecasting of both local precipitation cores and mesoscale precipitation systems.
The progressive diagnostic reward preserves mesoscale organization during early denoising through global cosine similarity, while masked LPIPS refines localized extreme precipitation cores during later stages.
Together, the two diagnostics coordinate structural and intensity refinement across scales.

\textbf{\name~achieves the best performance on POD and HSS. }
The higher POD shows that \name~recovers more valid precipitation events missed by the pretrained model, while the improved HSS indicates that these additional detections do not compromise overall forecast skill.
This benefit mainly stems from distilling validated corrections from the privileged teacher, allowing the student to internalize effective spatial adjustments.

Moreover, \name~demonstrates strong generalization in cross-dataset experiments. As shown in Table~\ref{tab:main_sevir_hko7}, it consistently outperforms SynCast on both SEVIR and HKO-7. More visual results are provided in Appendix D.

\subsection{Ablation Studies}
\subsubsection{Effect of the Teacher Correction Strength}
\begin{table}[t!]
\centering
\small
\setlength{\tabcolsep}{4.5pt}
\begin{tabular}{cccccc}
\toprule
$\zeta$ & CSI-35 & CSI-40 & CSI-47 & CSI-Avg & HSS \\
\midrule
0    & 0.227 & 0.140 & 0.069 & 0.280 & 0.403 \\
10   & 0.234 & 0.145 & 0.073 & 0.284 & 0.411 \\
\textbf{100}
     & \textbf{0.269}
     & \textbf{0.166}
     & \textbf{0.106}
     & \textbf{0.306}
     & \textbf{0.440} \\
1000 & 0.230 & 0.145 & 0.071 & 0.282 & 0.407 \\
\bottomrule
\end{tabular}
\caption{Ablation study of the teacher correction strength $\zeta$ for CasCast on the MeteoNet dataset.}
\label{tab:dps_scale}
\end{table}
To examine how teacher correction strength affects distillation, we vary $\zeta$ from $0$ to $1000$.
When $\zeta=0$, no teacher correction is introduced, leaving preference learning confined to candidates from student policy.
As shown in Table~\ref{tab:dps_scale}, moderate correction improves all metrics, with the best performance achieved at $\zeta=100$.
This shows that the student can internalize useful corrective behaviors introduced by the teacher.
However, when $\zeta$ is increased to $1000$, the corrected candidates deviate excessively from the student distribution, causing performance to fall close to the baseline without teacher correction.
Overall, effective teacher distillation requires a balance between correction magnitude and student learnability.

\subsubsection{Effect of the Progressive Variance Adaptive Diagnostic Reward}



\begin{table}[t!]
\centering
\small
\setlength{\tabcolsep}{4.2pt}
\renewcommand{\arraystretch}{1.08}

\begin{tabular}{@{}lcccccc@{}}
\toprule
\multirow{2}{*}{Dataset}
& \multicolumn{4}{c}{Reward Components}
& \multirow{2}{*}{CSI-mid}
& \multirow{2}{*}{CSI-high} \\
\cmidrule(lr){2-5}
& Global & Local & Prog. & Var. & & \\
\midrule

\multirow{3}{*}{SEVIR}
& \checkmark &            &            &            & 0.313 & 0.170 \\
& \checkmark & \checkmark & \checkmark &            & 0.321 & 0.179 \\
& \checkmark & \checkmark & \checkmark & \checkmark
& \textbf{0.326} & \textbf{0.186} \\
\midrule

\multirow{3}{*}{MeteoNet}
& \checkmark &            &            &            & 0.252 & 0.093 \\
& \checkmark & \checkmark & \checkmark &            & 0.266 & 0.101 \\
& \checkmark & \checkmark & \checkmark & \checkmark
& \textbf{0.269} & \textbf{0.106} \\
\midrule

\multirow{3}{*}{HKO-7}
& \checkmark &            &            &            & 0.395 & 0.147 \\
& \checkmark & \checkmark & \checkmark &            & 0.398 & 0.149 \\
& \checkmark & \checkmark & \checkmark & \checkmark
& \textbf{0.402} & \textbf{0.154} \\
\bottomrule
\end{tabular}
\caption{Ablation study of the progressive variance adaptive diagnostic reward.
\emph{Prog.} denotes the scale prior determined by denoising progress, while
\emph{Var.} denotes candidate score variance reweighting.
CSI-mid and CSI-high are evaluated at thresholds of 160 and 219 for SEVIR,
35 and 47 for MeteoNet, and 5 and 30 for HKO-7, respectively.
}
\label{tab:reward_ablation_simplified}
\end{table}
Table~\ref{tab:reward_ablation_simplified} evaluates the effectiveness of progressive transition and variance reweighting in reward.
Compared with global cosine similarity alone, progressively shifting toward the local masked-LPIPS diagnostic improves CSI-high across all datasets, indicating that evaluating precipitation cores during later denoising stages better captures sparse local structures overlooked by global alignment.
Variance reweighting further improves both CSI levels by emphasizing the diagnostic that better separates the current candidates. 
Together, the full reward makes preference construction responsive to both denoising progress and candidate discriminability.

\subsubsection{Effect of the On-Policy Preference Construction}
\begin{figure}[t]
    \centering
    \includegraphics[width=0.95\linewidth]{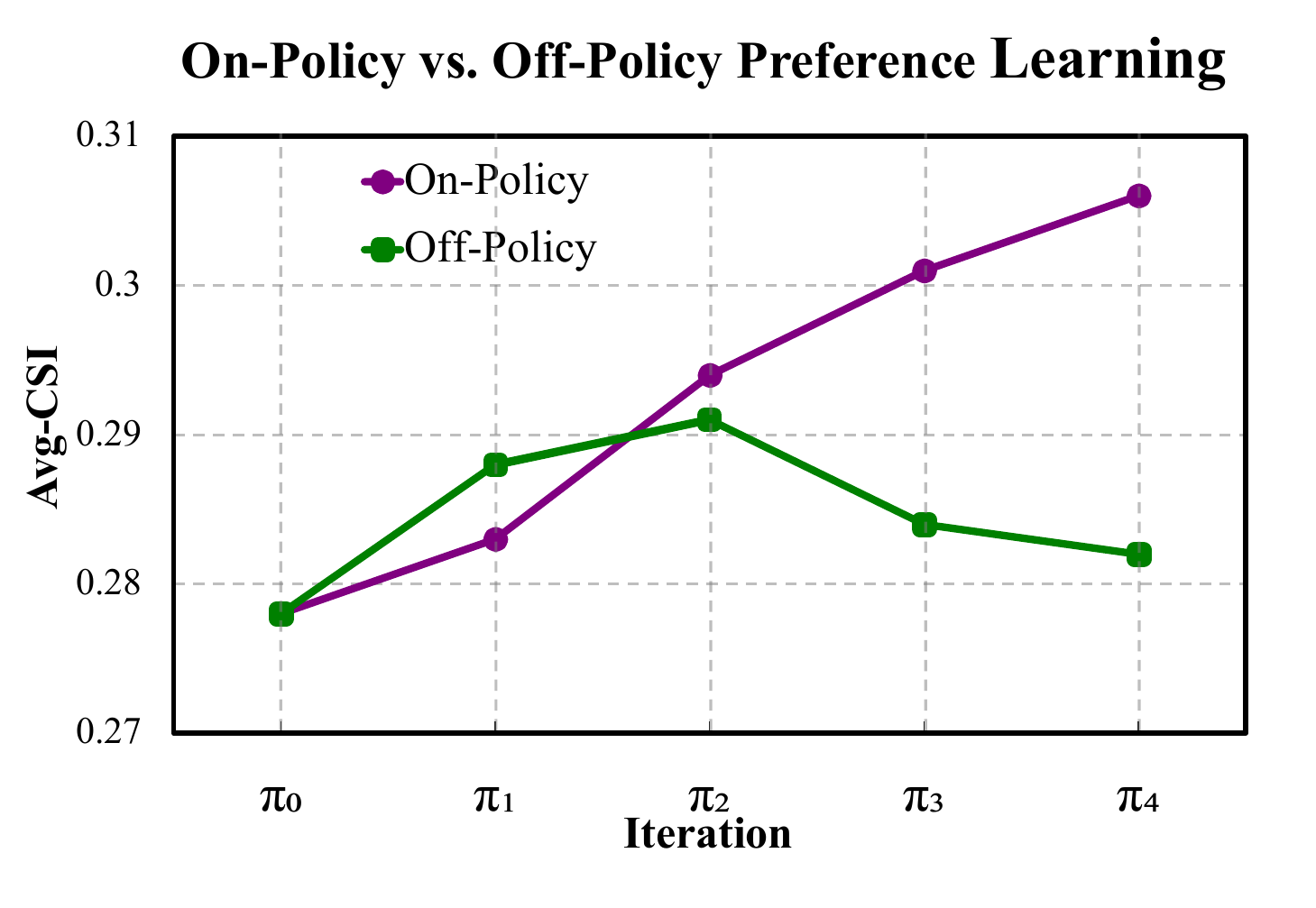}
    \caption{On-policy and off-policy preference learning across policy iterations for CasCast on MeteoNet.}
    \label{fig:on_off_policy}
\end{figure}
We compare on-policy and off-policy preference construction, where off-policy uses a fixed preference set collected once from the initial policy $\pi_0$.
As shown in Fig.~\ref{fig:on_off_policy}, off-policy learning peaks at $\pi_2$ and subsequently degrades, whereas on-policy learning continuously improves Avg-CSI.
The diverging trends reflect the growing mismatch between fixed preferences and the evolving policy, while on-policy reconstruction maintains supervision aligned with the current policy.

\subsubsection{Effect of the Timestep Range of Optimization}
\begin{table}[t]
\centering
\small
\setlength{\tabcolsep}{4pt}
\begin{tabular}{ccccccc}
\toprule
Range of $t$ & CSI-35 & CSI-40 & CSI-47 & CSI-Avg & POD & HSS \\ 
\midrule
$[0, 200]$   
& 0.226 & 0.138 & 0.070 & 0.281 & 0.353 & 0.401 \\
$[250, 450]$ 
& 0.225 & 0.140 & 0.069 & 0.279 & 0.357 & 0.403 \\
$[450, 750]$ 
& 0.259 & 0.141 & 0.065 & 0.278 & 0.355 & 0.396 \\
$[700, 900]$ 
& \underline{0.260} & \underline{0.162} & \underline{0.089}
& \underline{0.298} & \underline{0.408} & \underline{0.434} \\ 
\midrule
$[0, 450]$   
& 0.231 & 0.145 & 0.071 & 0.282 & 0.362 & 0.412 \\
$[0, 700]$   
& 0.242 & 0.154 & 0.081 & 0.287 & 0.396 & 0.419 \\
$[0, 900]$   
& \textbf{0.269} & \textbf{0.166} & \textbf{0.106}
& \textbf{0.306} & \textbf{0.446} & \textbf{0.440} \\ 
\bottomrule
\end{tabular}
\caption{Ablation study of the optimization timestep ranges $t$ for CasCast on the MeteoNet dataset.}
\label{tab:sampling_range_ablation}
\end{table}
Table~\ref{tab:sampling_range_ablation} ablates the timestep range, with broader ranges generally yielding better performance.
Notably, $[700,900]$ alone achieves an Avg-CSI of $0.298$, close to the $0.306$ obtained over the full range $[0,900]$.
This suggests that large timesteps provide most of the gain by correcting precipitation organization before local structures are established, while the full range further improves performance through later refinement of intense precipitation cores.
This finding is also consistent with the larger gains of latent space models in Table~\ref{tab:model_comparison} and \ref{tab:main_sevir_hko7}, as their compact representations support reliable preference construction over a wider and noisier denoising range.

\section{Conclusion}
We propose \name, an on-policy preference optimization framework via self-distillation for precipitation nowcasting. 
\name~uses privileged future radar observations to construct corrected candidates on the evolving policy and a progressive variance adaptive diagnostic reward to form stepwise preferences. 
Experiments demonstrate consistent improvements across datasets and models, highlighting the strong potential of \name~for extreme precipitation nowcasting.

\section{Acknowledgements}
This work was supported by the Shanghai Artificial Intelligence Laboratory, the Joint Fund for Meteorology of the National Natural Science Foundation of China (U2442217), the JC STEM Lab of AI for Science and Engineering funded by The Hong Kong Jockey Club Charities Trust, the MTR Research Funding (MRF) Scheme (CHU-24003), and the Research Grants Council of Hong Kong (Project No. CUHK14213224). 
This work was conducted during her internship at the Shanghai Artificial Intelligence Laboratory.

\bibliography{ref}
\end{document}